\documentclass[10pt,twocolumn,letterpaper]{article}

\usepackage{array}
\usepackage{booktabs}
\usepackage{tabularx}
\usepackage{cvpr}     
\definecolor{cvprblue}{rgb}{0.21,0.49,0.74}
\usepackage[pagebackref,breaklinks,colorlinks,allcolors=cvprblue]{hyperref}

\def\confName{CVPR}
\def\confYear{2027}

\title{VLX-Decide: A System One Model for Multimodal Agents across Digital and Physical Environments}

\author{Tiancheng Zhao, Peng Liu, Yibo Ma, Chunxin Fang, Kyusong Lee\\
Om AI Research\\
{\tt\small Project Page:~\url{https://github.com/om-ai-lab/VLX-Decide}}
}

\begin{document}
\maketitle
\begin{abstract}

Multimodal agents operating in digital and physical environments must repeatedly choose among alternatives grounded in the current observation, from interface elements on a screen to feasible robot trajectories. We introduce \textbf{VLX-Decide}, a System 1 decision model that maps an instruction and multimodal context to a probability distribution over supplied candidates in a single forward pass. VLX-Decide introduces a Mixture of Readouts (MoR) that combines answer-code prediction with a learned gate for matching the query to each candidate’s representation. We train 2B and 27B models using recursive self-improvement (RSI), with recurring evaluation errors guiding successive training runs. In a controlled three-seed text study, MoR improves in-domain accuracy by 1.0 percentage point overall and by 4.1 points on questions with ten or more candidates. Over successive RSI rounds, the 2B model improves from 35.3 to 64.5 on the public Decision Index text track. We also introduce the Multimodal Agent Decision Index (MADI), a held-out benchmark of 4,400 image and video decisions spanning six grounded capabilities. VLX-Decide-27B leads all 29 baselines across all six capabilities, achieving a MADI6 score of 85.9. VLX-Decide-2B scores 80.4, exceeding the strongest baseline, a 27B model, by 9.2 points.
\end{abstract}

\begin{figure*}[t]
    \centering
    \includegraphics[width=\textwidth]{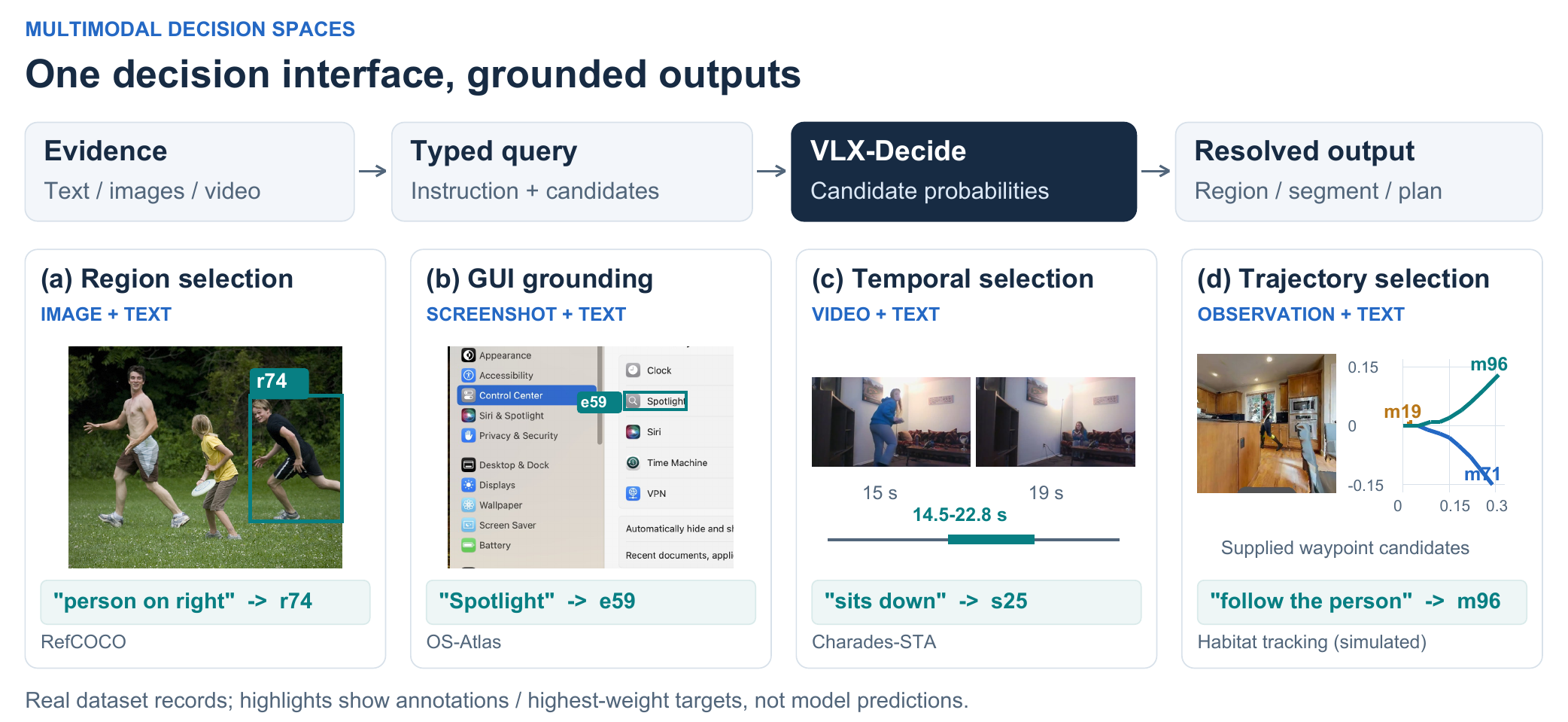}
    \caption{Multimodal decision contract.
    Context and candidate domains are specified independently.
    A typed question and its supplied candidates are evaluated
    to produce a probability distribution over answer codes,
    which map back to stable candidate identifiers.
    The selected identifier resolves to the original geometry,
    media, or supplied plan.
    Examples illustrate text-to-image selection,
    screenshot-to-GUI grounding, video-to-segment selection,
    and observation-to-trajectory selection.
    Scenes and probabilities are illustrative, not model measurements.}
    \label{fig:decision_contract}
\end{figure*}
\section{Introduction}
\label{sec:intro}

Choosing a button on a screen, locating an event in a video, and selecting a feasible robot trajectory all require an agent to answer the same question: which of the available alternatives best satisfies the instruction given the current observation? The alternatives differ in form, but each decision ultimately refers to a specific element, interval, or action. Vision--language models commonly express such decisions in free-form text, leaving the agent to parse the response and map it back to the environment. Even when this mapping succeeds, the selected answer alone gives the agent little information about the relative plausibility of competing choices.

We introduce \textbf{VLX-Decide}, a \emph{System~1} decision model for multimodal agents in digital and physical environments. Given an observation, an instruction, and a finite set of candidates, VLX-Decide returns a probability distribution over the candidates in a single forward pass. We use System~1 in the sense of direct decision inference~\cite{almeida2026introducing}. The underlying judgments can require spatial reasoning, temporal understanding, or an assessment of task progress. The surrounding agent supplies the alternatives and uses the distribution to select a target, verify a condition, or choose its next action.

The decision interface separates the observation modality from the form of the candidates. For example, the same video can support a choice among temporal intervals when localizing an event or among trajectories when selecting the next motion. Each candidate carries a stable identifier that links its score to the original object, interval, or action. A region retains this identity whether it is presented as coordinates, a visual mark, or an image crop. This representation allows heterogeneous tasks to share a training objective: categorical labels, geometric similarity scores, and teacher predictions all define target distributions over the supplied candidates.

To score the alternatives, we propose a \emph{Mixture of Readouts} (MoR). An answer-code readout predicts the label assigned to each option from the final prompt state. A complementary readout matches that state directly against a pooled representation of each candidate's tokens. A learned gate controls how much the content match contributes to the final score. In a controlled three-seed text study, MoR improves in-domain accuracy by 1.0 percentage point overall and by 4.1 points on questions with ten or more candidates. It also increases agreement under candidate-order reversal from 88.7\% to 90.9\%.

We train VLX-Decide at 2B and 27B parameters on text decisions and grounded examples from 24 multimodal datasets. Training uses \emph{recursive self-improvement} (RSI): recurring errors guide targeted changes to the training recipe, and successive runs are evaluated for improvements and regressions. Across RSI rounds, VLX-Decide-2B improves from 35.3 to 64.5 on the public Decision Index text track~\cite{apolinario2026decisionindex}.

To evaluate grounded decisions, we introduce the \textbf{Multimodal Agent Decision Index (MADI)}, a benchmark of 4,400 image and video decisions spanning six capabilities: perception and counting, referential grounding, spatial understanding, temporal understanding, action and state understanding, and motion and trajectory selection. MADI is held out from training, checkpoint selection, and RSI. VLX-Decide-27B achieves a MADI$_6$ score of 85.9 and leads all 29 evaluated baselines on every capability. VLX-Decide-2B scores 80.4, exceeding the strongest baseline, a 27B decision model, by 9.2 points. On the complementary Decision Index text track, VLX-Decide-27B scores 75.1, the highest among the models compared.

Our contributions are threefold:
\begin{itemize}
    \item We introduce VLX-Decide and a shared decision interface that maps multimodal observations to distributions over textual, spatial, temporal, and action candidates in one forward pass.
    \item We propose MoR and train VLX-Decide using RSI. Controlled readout experiments quantify the contribution of candidate-content matching, and an analysis across training rounds tracks the gains achieved during RSI.
    \item We introduce MADI and evaluate 29 baselines across six grounded capabilities. Both VLX-Decide models surpass the strongest baseline on MADI$_6$, and the 27B model leads on all six capabilities.
\end{itemize}

\section{Related Work}
\label{sec:related_work}

\paragraph{Direct decision models.}
Jev introduces typed decisions and probability outputs for agent applications~\cite{almeida2026introducing}. Open systems explore several ways to score alternatives. LAYA uses a bidirectional encoder and option-marker scoring~\cite{convaiinnovations2026laya}. KEV relates option representations to a question-final representation through a pointer head~\cite{palmer2026kev}. Other systems use final-position answer-code scoring~\cite{d3_2026} or candidate matching with pretrained query--key projections~\cite{mjev_spatial2026}. VLX-Decide mixes code scoring with a gated candidate readout and applies the resulting interface to textual and grounded candidates. Section~\ref{sec:ablations} isolates the effect of the candidate readout under matched training conditions.

\paragraph{Multimodal agents.}
Agent systems connect perception, memory, planning, and execution. Early work learns multimodal state representations and hierarchical policies for visual dialogue~\cite{zhang2018multimodal}. OmAgent combines memory retrieval with recursive task decomposition for video understanding~\cite{zhang2024omagent}. Cradle and Agent S organize perception and planning for computer use~\cite{tan2024cradle,agashe2025agent}. In physical environments, VoxPoser constructs 3D value maps for manipulation, and NavGPT reasons over observations and available navigation directions~\cite{huang2023voxposer,zhou2024navgpt}. VLX-Decide addresses a recurring operation within these systems, evaluating supplied alternatives against the current observation and instruction.

\paragraph{Grounding and embodied understanding.}
Grounding methods associate language with visual entities. SAM supports promptable segmentation~\cite{kirillov2023segment}, Grounding DINO performs language-conditioned detection~\cite{liu2024grounding}, and VLM-FO1 uses fine-grained region representations for localization~\cite{liu2025vlm}. Embodied models extend this understanding to spatial relations, task state, and planning~\cite{team2025gemini,dang2026rynnbrain}. Our candidate interface exposes regions, points, intervals, and supplied trajectories as addressable alternatives. Its performance consequently depends on both candidate coverage and the model's ability to distinguish valid choices.

\paragraph{Evaluation.}
Decision Index evaluates general text and vision decisions~\cite{apolinario2026decisionindex}. CV-Bench, ERQA, RefSpatial-Bench, RoboSpatial, and VSI-Bench examine complementary visual and embodied capabilities~\cite{tong2024cambrian,team2025gemini,zhou2026roborefer,song2025robospatial,yang2025thinking}. MADI organizes grounded decisions under one interface and reports results by capability.

\begin{figure*}[ht]
    \centering
    \includegraphics[width=\textwidth]{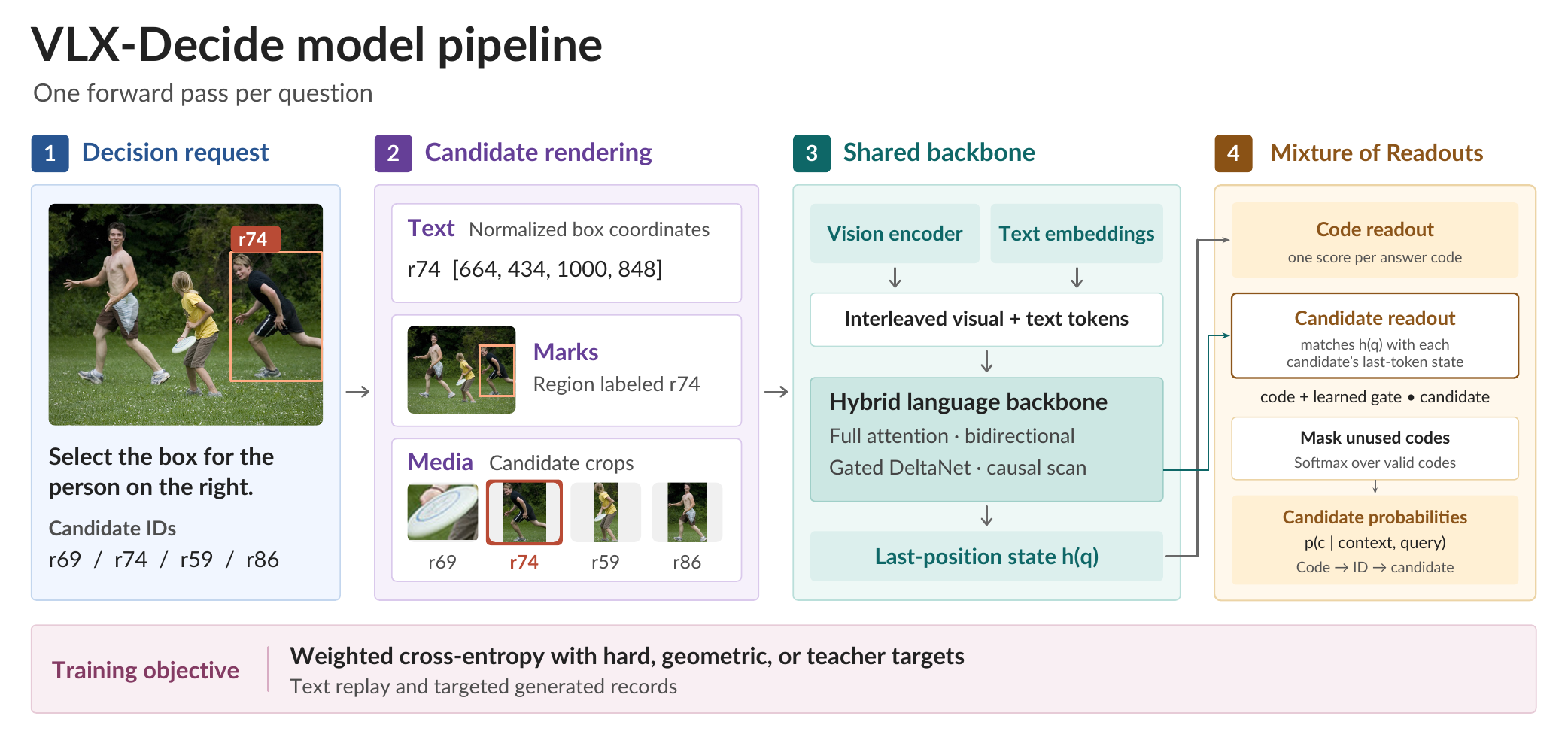}
    \caption{VLX-Decide inference and learning. Candidates are represented as coordinate text, visual marks, or inline media. The shared backbone encodes the context, instruction, and candidates. The Mixture of Readouts (MoR) combines answer-code scores with a gated match to each candidate's last-token state where valid spans are available. Softmax over valid alternatives gives probabilities linked to the original candidate identifiers. Training uses weighted cross-entropy with hard, geometric, or teacher targets.}
    \label{fig:model_pipeline}
\end{figure*}

\section{Multimodal Decision Interface}
\label{sec:formulation}
VLX-Decide takes an observation, a question, and a set of alternatives. It returns probabilities associated with the alternatives' original identifiers. Figure~\ref{fig:decision_contract} illustrates this interface across candidate domains.

\subsection{Context, Questions, and Candidates}
\label{sec:context_candidates}
The context is $x=(s,\mathcal{I},\mathcal{V})$, where $s$ contains text or structured state, and $\mathcal{I}$ and $\mathcal{V}$ contain optional images and videos. A question is $q=(u,\tau,\mathcal{C},g)$, where $u$ is the instruction, $\tau$ is the decision type, $\mathcal{C}$ is the candidate set, and $g$ is an optional subject. For example, a verification question can use $g$ to identify the region whose contents should be checked.

Each candidate $c_j=(k_j,d_j)$ contains a stable identifier $k_j$ and a description $d_j$. The description can specify a textual answer, point, box, polygon, video moment, temporal interval, trajectory, image, or clip. Spatial candidates record their source image or frame and coordinate convention. Temporal candidates record their source video and timestamps. Trajectories record their reference frame and horizon. Candidates can also include a rejection option such as ``none of these.''

Input and output domains are specified independently. A screenshot can support a choice among GUI elements, while a video can support either a textual judgment or selection of a temporal interval. The candidate identifier provides the link from the model output to the geometry, media, or action used by the application.

\subsection{Three Decision Types}
\label{sec:typed_decisions}
For $K$ candidates, the model predicts
\begin{equation}
    \mathbf{p}_{\theta}=p_{\theta}(\cdot\mid x,q)\in\Delta^{K-1}.
    \label{eq:decision_distribution}
\end{equation}
The probabilities are nonnegative and sum to one. The interface supports three output interpretations.

\paragraph{Selection (\texttt{choice}).}
The selected identifier is $\hat{k}=k_{\arg\max_j p_{\theta,j}}$. Resolving this identifier retrieves the original candidate, including its geometry or associated action.

\paragraph{Verification (\texttt{noul}).}
The ordered alternatives are $(\mathrm{false},\mathrm{true})$. The output is $\hat{v}=p_{\theta}(\mathrm{true}\mid x,q)$, the probability assigned to the proposition. Separate questions can evaluate multiple predicates about the same subject.

\paragraph{Ordinal assessment (\texttt{score}).}
For $L$ ordered levels, the model returns a distribution and its expected level,
\begin{equation}
    \hat{r}=\sum_{\ell=0}^{L-1}\ell\,p_{\theta}(\ell\mid x,q).
\end{equation}
A task-specific mapping converts this level to a quantity such as a count or distance when appropriate.

\subsection{Use within an Agent}
\label{sec:decision_semantics}
A detector, GUI parser, temporal proposal generator, or planner constructs the candidates. VLX-Decide evaluates them, and the application resolves the selected identifier and executes the corresponding operation. Each question requires one forward pass, with batching available for multiple questions.

Probabilities are conditional on the supplied set. Adding or duplicating alternatives can change the distribution, and successful selection requires that the set contain a valid target. We therefore distinguish candidate coverage from selection accuracy. A rejection candidate expresses that the supplied choices are unsuitable. An application can separately implement abstention based on confidence or missing evidence.
\begin{figure*}[ht]
    \centering
    \includegraphics[width=\textwidth]{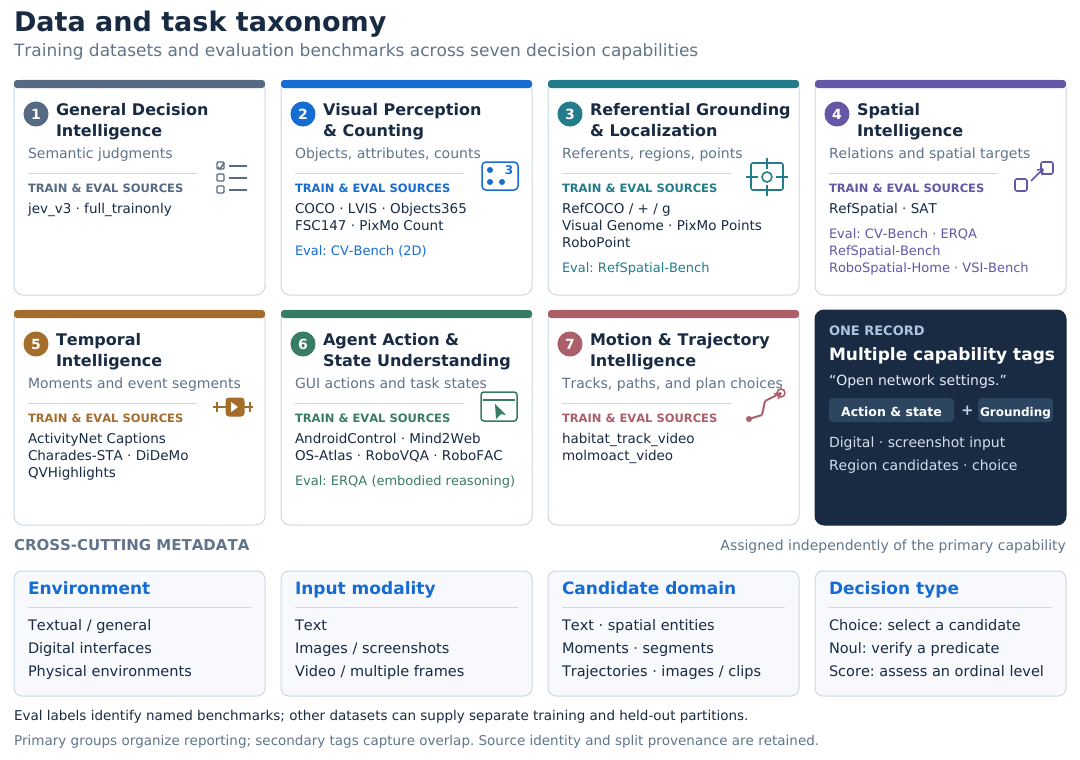}
    \caption{Seven decision capabilities organize training sources and evaluation tasks. Records additionally describe their environment, input modality, candidate domain, and decision type.}
    \label{fig:task_taxonomy}
\end{figure*}

\section{Model and Learning}
\label{sec:method}
VLX-Decide renders each question and its candidates into a shared input, encodes that input once, and scores the valid alternatives. Figure~\ref{fig:model_pipeline} shows the three stages. The Mixture of Readouts (MoR) gives candidate content a direct role in the final score.

\subsection{Candidate Rendering}
\label{sec:candidate_rendering}
A renderer constructs the prompt
\begin{equation}
    \widetilde{x}_q=\mathcal{R}_r(x,q),\qquad
    r\in\{\texttt{text},\texttt{marks},\texttt{media}\}.
\end{equation}
It assigns each candidate a single-token answer code and preserves the mapping to its original identifier. The same procedure is used during training and inference. An optional subject is rendered alongside the question.

\paragraph{Text.}
Candidates are described with text and structured coordinates. Boxes and points use a normalized $0$--$1000$ image grid, temporal candidates use seconds, and trajectories use ordered waypoints. References identify the source media when the context contains multiple images or videos. This mode adds no candidate-specific visual tokens.

\paragraph{Marks.}
Candidates are drawn as labeled points, boxes, polygons, or paths on the referenced images or video frames. The option text names the corresponding label. Physical-coordinate trajectories retain waypoint descriptions unless an image projection is available. Temporal candidates retain timestamp descriptions.

\paragraph{Media.}
A candidate's description is followed by its visual content, such as a context-expanded region crop, sampled frame, video clip, or image with a path overlay. This representation adds candidate-specific appearance at the cost of additional preprocessing and visual tokens. Source converters determine sampling budgets and fallbacks for large candidate sets.

\subsection{Encoding the Question and Candidates}
\label{sec:backbone_readout}
The model encodes interleaved visual and text tokens with a hybrid language backbone. Full-attention layers use bidirectional attention over valid prompt tokens, and Gated DeltaNet layers retain a causal scan. Let
\begin{equation}
    H=F_{\theta}(\widetilde{x}_q)\in\mathbb{R}^{N\times d},
    \qquad h_q=H_{\mathrm{last}},
\end{equation}
where $N$ is the prompt length and $d$ is the hidden dimension. The final prompt state $h_q$ summarizes the decision instruction in context. Candidate token states provide contextual representations of the alternatives.

\subsection{Mixture of Readouts}
MoR scores each candidate with two readouts of the same backbone states and mixes them through a learned gate: an answer-code readout of the final prompt state, and a candidate readout of each candidate's own tokens.
\paragraph{Code readout.}
A linear readout $W\in\mathbb{R}^{255\times d}$ has one row per supported answer code. If candidate $c_j$ is assigned code $a_j$, its score is
\begin{equation}
    s_j^{\mathrm{code}}=w_{a_j}^{\top}h_q.
    \label{eq:score_code}
\end{equation}
This pathway predicts the code associated with the candidate from the final prompt state.

\paragraph{Candidate readout.}
The renderer records the token span $S_j$ containing each candidate's description. A pooling step maps the final hidden states over $S_j$ to one candidate vector $e_j$, which is compared with the final prompt state,
\begin{align}
    e_j &= H_{\ell_j},\qquad \ell_j=\max S_j,
    \label{eq:pointer_pool}\\
    u_j &= \frac{(U_Qh_q)^{\top}(U_Ke_j)}{\sqrt{m}},
    \label{eq:pointer_score}
\end{align}
where $U_Q,U_K\in\mathbb{R}^{m\times d}$ and $m=256$. VLX-Decide uses the state of the candidate's last token (Eq.~\ref{eq:pointer_pool}). Bidirectional attention allows this state to incorporate the whole description, the question, and the other alternatives. The implementation also supports two other pools. The \emph{mean} pool averages the span, $e_j=\frac{1}{|S_j|}\sum_{t\in S_j}H_t$. The \emph{marker} pool appends an existing special token (\texttt{<|object\_ref\_end|>}) after each candidate and uses that token's state. The mean and last-token pools read the unchanged prompt; the marker pool changes it. The candidate readout consequently provides a direct comparison with candidate content. Its contextual states still depend on the input sequence, so order robustness is an empirical property.

\paragraph{Mixing the readouts.}
A learned scalar gate $\gamma$ mixes the two readouts,
\begin{align}
    s_j &= w_{a_j}^{\top}h_q+\gamma u_j,
    \label{eq:score_pointer}\\
    p_{\theta,j} &= \frac{\exp(s_j/T)}{\sum_{i=1}^{K}\exp(s_i/T)},
    \qquad K\leq255,
    \label{eq:code_readout}
\end{align}
where $T>0$ is the temperature. Unused codes are masked before normalization. We initialize $\gamma=0$, making the initial predictions identical to the code readout (for the last-token and mean pools, which leave the prompt unchanged). The randomly initialized projections then learn jointly with the gate and code scores. The additional parameter count is $2md+1$, approximately 0.5M when $d=1024$. Both pathways reuse the same backbone computation.

Candidate spans are recovered from character offsets and adjusted for media-placeholder expansion. Inline candidate media currently prevents reliable recovery of these spans. Such questions use $u_j=0$. The candidate readout therefore applies to supported text, coordinate, and marked-image candidates; for other questions MoR reduces to the code readout. Prior work also uses option-to-question matching~\cite{palmer2026kev}. Here, it enters as a gated readout within the shared multimodal decision interface.

When initializing from a vision--language model, code-readout rows are copied from the corresponding language-head rows. An existing decision checkpoint retains both readouts and the gate. The output codes are mapped back to the original candidate identifiers after scoring.

\subsection{Supervision}
\label{sec:learning_targets}
Each answered question has a target distribution $\mathbf{t}$ over its candidates. This common representation supports three supervision sources.

\paragraph{Annotation targets.}
Categorical labels produce one-hot targets. A binary target $v\in[0,1]$ becomes $(1-v,v)$. For a fractional ordinal level $\ell$, let $a=\lfloor\ell\rfloor$ and $\delta=\ell-a$. When $\delta>0$, assign $t_a=1-\delta$ and $t_{a+1}=\delta$. Integer levels use a one-hot target. The expected target level equals the annotation.

\paragraph{Geometric targets.}
For reference annotation $y$, graded candidate agreement gives
\begin{equation}
    t_j=\frac{\exp(\operatorname{sim}(c_j,y)/\beta)}
    {\sum_i\exp(\operatorname{sim}(c_i,y)/\beta)},\qquad\beta>0.
    \label{eq:geometric_targets}
\end{equation}
Similarity can be box IoU, temporal IoU, or negative average displacement error for a trajectory. Some tasks use other annotation-based distributions, including uniform mass over frames within a labeled interval. These targets encode agreement with the supplied geometry.

\paragraph{Teacher targets.}
A teacher evaluates the same question and returns probabilities aligned with the student's candidate identifiers. It must support the selected rendering. Training against the complete distribution retains information about competing alternatives.

\subsection{Optimization}
\label{sec:training_objective}
For answered questions indexed by $k$, training minimizes
\begin{equation}
    \mathcal{L}=-\frac{1}{\sum_k\omega_k}
    \sum_k\omega_k\sum_{j=1}^{K_k}t_{k,j}\log p_{\theta,k,j},
    \label{eq:training_loss}
\end{equation}
where each question inherits its source record's weight $\omega_k$. For soft targets, this equals $\mathrm{KL}(\mathbf{t}\Vert\mathbf{p}_{\theta})$ up to the target entropy.

Text-decision replay is mixed with grounded supervision. Categorical options are shuffled with probability 0.5, with codes and targets reassigned consistently. Binary and ordinal orders remain fixed. Optimization uses AdamW and FSDP2 with FP32 master weights and bfloat16 backbone computation where supported. The vision encoder is fixed in the current configuration. Questions are grouped by planned sequence length under a padded-token budget, and loss normalization covers devices and accumulation steps. Section~\ref{sec:experiment_models} gives the current run configuration.

\begin{figure}[ht]
    \centering
    \includegraphics[width=8cm]{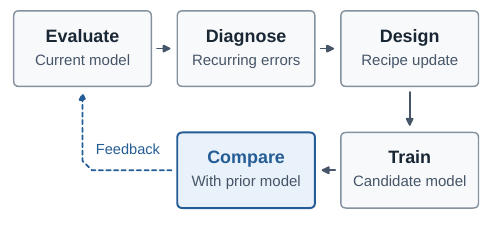}
    \caption{The training loop of Recursive Self-Improvement}
    \label{fig:rsi_train}
\end{figure}

\subsection{Recursive Self-Improvement}
\label{sec:rsi}
We train VLX-Decide through a recursive self-improvement (RSI) loop in which evaluation results guide the design of the next training run (Figure~\ref{fig:rsi_train}). Each round begins with an evaluation of the current model. We group errors by task, environment, and decision capability, and compare them with failures recorded in earlier rounds to identify persistent weaknesses. Using this history, planning agents propose a targeted change to the training recipe, such as generating examples for an underrepresented scenario, adjusting the data mixture or optimization hyperparameters, or testing an alternative readout design. Each proposal names the failure pattern it addresses and undergoes independent review. For proposals that introduce synthetic data, independent verifier models must agree on the intended answer, and examples must pass checks for duplication, evaluation-set overlap, and unintended shortcuts. Once a proposal is approved, the system trains a new model and compares it with the previous reference model on both the targeted capability and the broader evaluation suite. The next round starts from the retained recipe and uses the recorded gains, regressions, and unresolved errors to select the next intervention.

\section{Data and Benchmark}
\label{sec:data}
A shared decision interface needs supervision across both candidate domains and reasoning demands. Our training inventory combines one text-decision corpus with 24 multimodal datasets. Table~\ref{tab:training_taxonomy} lists the sources, and Figure~\ref{fig:task_taxonomy} shows their capability groups. The current mixture size is given in Section~\ref{sec:experiment_models}.

\begin{table*}[t]
    \centering
    \small
    \begin{tabularx}{\textwidth}{
        @{}p{0.23\textwidth}Xp{0.25\textwidth}@{}
    }
        \toprule
        \textbf{Primary capability}
        & \textbf{Training datasets}
        & \textbf{Decision tasks} \\
        \midrule

        General Decision Intelligence
        & tasksource-jev-typed-decisions~\cite{tasksource2026jev,sileo2024tasksource}
        & Text-based selection, verification, and scoring
          over 636 source datasets. \\[0.5em]

        Visual Perception \& Counting
        & COCO~\cite{lin2014microsoft}, LVIS~\cite{gupta2019lvis},
          Objects365~\cite{shao2019objects365}, FSC-147~\cite{ranjan2021learning},
          PixMo-Count~\cite{deitke2025molmo}
        & Object and attribute judgments, candidate-object
          selection, and count assessment. \\[0.5em]

        Referential Grounding \& Localization
        & RefCOCO, RefCOCO+~\cite{kazemzadeh2014referitgame,yu2016modeling},
          RefCOCOg~\cite{mao2016generation}, Visual Genome~\cite{krishna2017visual},
          PixMo-Points~\cite{deitke2025molmo}, RoboPoint~\cite{yuan2024robopoint}
        & Referent identification, region matching,
          and point selection. \\[0.5em]

        Spatial Intelligence
        & RefSpatial~\cite{zhou2026roborefer}, SAT~\cite{ray2025sat}
        & Spatial-relation judgments and
          instruction-conditioned spatial decisions. \\[0.5em]

        Temporal Intelligence
        & ActivityNet Captions~\cite{krishna2017dense},
          Charades-STA~\cite{sigurdsson2016hollywood,gao2017tall},
          DiDeMo~\cite{hendricks2017localizing},
          QVHighlights~\cite{lei2021detecting}
        & Event-segment selection, moment identification,
          and temporal relevance assessment. \\[0.5em]

        Agent Action \& State Understanding
        & AndroidControl~\cite{li2024effects},
          Multimodal-Mind2Web~\cite{deng2023mind2web,zheng2024gpt},
          OS-Atlas~\cite{wu2025atlas}, RoboVQA~\cite{sermanet2024robovqa},
          RoboFAC~\cite{lu2025robofac}
        & GUI target/action decisions and embodied
          task-state judgments, according to source annotations. \\[0.5em]

        Motion \& Trajectory Intelligence
        & Habitat person following (ours), MolmoAct~\cite{lee2025molmoact}
        & Tracking-related decisions and selection among
          annotated or constructed trajectory alternatives. \\

        \bottomrule
    \end{tabularx}
    \caption{Training datasets organized by primary decision
    capability. Assignments describe reporting groups; individual
    examples may support multiple capabilities. RoboVQA items use
    the Cosmos-Reason1 release~\cite{azzolini2025cosmos}. Habitat
    person following is our own data, collected in
    Habitat-Sim~\cite{savva2019habitat} on HM3D~\cite{ramakrishnan2021hm3d}
    and Matterport3D~\cite{chang2017matterport3d} scenes in the
    EVT-Bench task settings~\cite{wang2025trackvla}. MolmoAct and
    Habitat episodes are used as video.}
    \label{tab:training_taxonomy}
\end{table*}

\begin{table*}[t]
    \centering
    \small
    \begin{tabularx}{\textwidth}{@{}llXrl@{}}
        \toprule
        \textbf{Track} & \textbf{Decision} & \textbf{Sources}
        & \textbf{Items} & \textbf{Capability} \\
        \midrule
        L1 & category grounding & COCO, LVIS, Objects365 & 309 & perception \& counting \\
        L2 & referring grounding & RefCOCO/+/g, Visual Genome & 400 & referential grounding \\
        L3 & pointing & RoboPoint & 72 & referential grounding \\
        L4 & instance counting & COCO, FSC-147, Objects365 & 171 & perception \& counting \\
        L5 & reasoned localization & RoboPoint & 48 & referential grounding \\
        L6 & embodied target tracking (video) & Habitat person following & 400 & motion \& trajectory \\
        \midrule
        R1 & static spatial relations & RefSpatial & 400 & spatial \\
        R2 & ego-motion and perspective & SAT & 400 & spatial \\
        R3 & task understanding and planning (video) & RoboVQA, RoboFAC; MolmoAct & 400 & action \& state; motion \\
        R4 & progress and success monitoring (video) & RoboVQA, RoboFAC; MolmoAct & 400 & action \& state; motion \\
        R5 & failure analysis and correction (video) & RoboFAC & 400 & action \& state \\
        R6 & action selection (video) & Habitat person following & 400 & motion \& trajectory \\
        \midrule
        C-gui & GUI action & AndroidControl, Mind2Web, OS-Atlas & 300 & action \& state \\
        C-time & temporal grounding (video) & Charades-STA, ActivityNet Captions, QVHighlights & 300 & temporal \\
        \bottomrule
    \end{tabularx}
    \caption{MADI tracks. Each item has one primary capability,
    given by its source (MolmoAct items of R3 and R4 belong to
    motion \& trajectory). Items per capability: perception \&
    counting 480, referential grounding 520, spatial 800, temporal
    300, action \& state 1,263, motion \& trajectory 1,037.}
    \label{tab:madi_tracks}
\end{table*}

\subsection{Seven Decision Capabilities}
\label{sec:capabilities}
The taxonomy describes what a decision requires.
\begin{itemize}
    \item \textbf{General decisions} cover textual selection, verification, and ordinal judgments. The text corpus contains approximately 2.5M questions drawn from the training splits of 636 tasksource datasets.
    \item \textbf{Perception and counting} identify objects, attributes, and quantities in an observation.
    \item \textbf{Referential grounding} associates an instruction with a region or point in the scene.
    \item \textbf{Spatial understanding} evaluates relations, reference frames, and object configurations.
    \item \textbf{Temporal understanding} identifies the frame or interval matching an event or instruction.
    \item \textbf{Action and state understanding} evaluates GUI operations, task progress, feasibility, and failure where source annotations support these judgments.
    \item \textbf{Motion and trajectories} compares observed tracks or supplied paths, with their coordinate system and temporal horizon recorded explicitly.
\end{itemize}

\subsection{Record Representation and Conversion}
\label{sec:taxonomy_metadata}
Each record has a primary capability for reporting and optional secondary tags. For example, choosing a GUI target can involve both grounding and action understanding. Separate metadata describes the environment, input modality, candidate domain, and decision type.

\label{sec:data_conversion}
Conversion retains the context, instruction, candidates, target distribution, and source provenance. Candidate identifiers remain stable across renderings. Alternatives include competing objects, nearby points, same-screen GUI elements, neighboring intervals, and perturbed paths. The target must preserve multiple valid alternatives when supported by the annotation. In particular, a demonstrated GUI action or trajectory can coexist with other valid choices.

Annotation-derived candidate sets measure discrimination with controlled target availability. Independently proposed candidates additionally require coverage evaluation. These settings must be identified when interpreting a selection score.

\subsection{MADI Construction}
\label{sec:data_splits}
MADI contains 4,400 image and video decisions from the evaluation splits of 21 training sources. Each item provides a typed request, an equivalent prompt for generative models, its source, and its primary capability. Items include selection among 2--24 options, binary verification, and ordinal assessment.

\paragraph{Sampling and filtering.}
We retain questions whose gold option has target probability at least 0.6 and remove items sharing an image or video with the training mixture. Each track contains up to 400 questions, or 300 for complementary tracks. Round-robin sampling balances sources and subtasks and takes one question per record before selecting a second. Binary answers are balanced. Candidate order is shuffled with a fixed seed, with rejection options placed last. Rendering is fixed per item.

\paragraph{Coverage.}
The items cover six grounded capabilities. General text decisions are evaluated through Decision Index~\cite{apolinario2026decisionindex}. A second view organizes the same items into 14 tracks covering localization, reasoning, GUI actions, and temporal grounding. Table~\ref{tab:madi_tracks} gives their counts and source mappings. Video action-selection tracks are evaluated offline on recorded observations.

\paragraph{Partitions and distribution.}
Splits are separated by original media, scene, or episode where available. Alternatives derived from one source example remain in the same partition. We keep MADI separate from the training data: MADI items come only from the evaluation splits, and every candidate item that uses an image or video file also referenced by the VLX-Decide multimodal training mixture is removed before sampling (29 items: 7 in L1 and 22 in L2). No MADI item is used for training, checkpoint selection, rendering selection, or the recursive self-improvement loop (Section~\ref{sec:rsi}). The release provides questions, answers, and permitted media under source-specific licenses. For the 179 C-time videos, users obtain the original files from the source datasets using the supplied filenames.

\begin{table*}[h]
    \centering
    \small
    \setlength{\tabcolsep}{3.4pt}
    \begin{tabular}{@{}lccccccc|ccccc@{}}
        \toprule
        & \multicolumn{7}{c|}{\textbf{Capability view}}
        & \multicolumn{5}{c}{\textbf{Track view}} \\
        \textbf{Model}
        & Perc. & Ground. & Spatial & Temp. & Act./St. & Motion & MADI$_6$
        & L & R & ER & C-gui & C-time \\
        \midrule
        VLX-Decide-2B (ours) & 92.9 & 88.6 & 65.9 & 70.6 & 75.1 & 89.0 & 80.4 & 86.4 & 75.8 & 81.1 & 81.4 & 70.6 \\
        VLX-Decide-27B (ours) & \textbf{96.2} & \textbf{93.4} & \textbf{76.0} & \textbf{75.7} & \textbf{83.0} & \textbf{91.0} & \textbf{85.9} & \textbf{89.9} & \textbf{80.5} & \textbf{85.2} & \textbf{93.0} & \textbf{75.7} \\
        Gemini 3.8 Flash (API, reasoning)\textsuperscript{$\ddagger$} & 86.6 & 85.8 & 62.2 & 42.8 & 78.7 & 66.5 & 70.4 & 77.8 & 62.9 & 70.4 & 89.9 & 42.7 \\
        Jev 1.14 (API)\textsuperscript{$\ast$} & 88.9 & 89.7 & 56.2 & 28.7 & 71.5 & 53.7 & 64.8 & 78.1 & 54.3 & 66.2 & 81.4 & 28.8 \\
        Gemini Decision 1 (API)\textsuperscript{$\S$} & 55.9 & 52.5 & 40.8 & 22.2 & 49.8 & 63.7 & 47.5 & 50.1 & 54.6 & 52.3 & 46.7 & 22.1 \\
        GPT-6 Luna Decisions (API)\textsuperscript{$\S$} & 58.3 & 67.9 & 29.4 & 27.6 & 53.2 & 48.2 & 47.4 & 55.4 & 43.9 & 49.6 & 53.7 & 27.7 \\
        Gemini 3.1 Flash-Lite (API, reasoning)\textsuperscript{$\ddagger$} & 55.3 & 50.4 & 25.4 & 19.1 & 43.5 & 45.6 & 39.9 & 42.4 & 39.6 & 41.0 & 36.6 & 19.0 \\
        \midrule
        D3-ultra (27B) & 88.5 & 90.3 & 69.0 & 46.2 & 73.8 & 59.2 & 71.2 & 83.9 & 58.1 & 71.0 & 86.4 & 46.3 \\
        Perplexity Decider v1.3 (27B) & 90.0 & 90.6 & 61.7 & 17.0 & 77.6 & 59.6 & 66.1 & 83.5 & 57.3 & 70.4 & 90.9 & 16.9 \\
        StartLux-Decision-v1.1-27B-Instant & 89.2 & 89.3 & 64.5 & 15.0 & 74.1 & 58.2 & 65.0 & 80.1 & 57.7 & 68.9 & 85.4 & 14.8 \\
        D3-flash (9B) & 80.3 & 86.5 & 52.9 & 39.1 & 73.0 & 54.4 & 64.3 & 75.4 & 53.0 & 64.2 & 81.4 & 39.1 \\
        D3-mini (4B) & 74.8 & 81.6 & 50.2 & 39.6 & 66.4 & 59.9 & 62.1 & 69.3 & 55.4 & 62.3 & 70.8 & 39.6 \\
        karpo-decision-31B & 69.5 & 64.7 & 52.0 & 17.0 & 63.2 & 66.9 & 55.5 & 60.9 & 58.2 & 59.5 & 65.8 & 16.9 \\
        LiquidAI d1-2B & 81.2 & 81.6 & 47.4 & 17.3 & 58.8 & 38.7 & 54.2 & 73.6 & 45.4 & 59.5 & 58.7 & 17.4 \\
        Valen-4B (4B) & 65.6 & 75.3 & 39.0 & 22.2 & 52.1 & 51.4 & 50.9 & 56.5 & 48.0 & 52.2 & 54.2 & 22.1 \\
        D3-nano & 63.9 & 73.5 & 39.7 & 24.4 & 56.9 & 45.1 & 50.6 & 58.5 & 45.6 & 52.0 & 60.3 & 24.6 \\
        Intern-Decision-4B (4B) & 73.8 & 78.5 & 41.2 & 8.0 & 54.1 & 42.5 & 49.7 & 63.6 & 45.3 & 54.4 & 55.2 & 8.1 \\
        Valen-2B & 64.7 & 60.5 & 29.1 & 17.0 & 49.5 & 43.5 & 44.1 & 49.8 & 37.0 & 43.4 & 57.2 & 16.9 \\
        D3-lite (0.8B) & 53.2 & 69.4 & 37.6 & 13.2 & 52.9 & 36.7 & 43.9 & 56.5 & 36.6 & 46.5 & 57.7 & 13.3 \\
        Jev-Style-2B v4 & 65.4 & 67.6 & 32.6 & 2.2 & 55.3 & 39.4 & 43.8 & 55.9 & 40.3 & 48.1 & 57.7 & 0.4 \\
        LiquidAI d1-Omni-2B & 62.5 & 72.6 & 36.0 & 12.6 & 42.4 & 31.9 & 43.0 & 62.4 & 33.0 & 47.7 & 41.6 & 12.8 \\
        Intern-Decision-2B & 59.1 & 64.4 & 24.5 & 6.5 & 45.6 & 39.2 & 39.9 & 50.3 & 36.6 & 43.5 & 43.7 & 6.6 \\
        QEV-2B & 52.7 & 52.0 & 28.7 & 4.0 & 44.4 & 56.4 & 39.7 & 40.6 & 48.4 & 44.5 & 41.1 & 2.4 \\
        D3-edge (0.6B) & 27.7 & 19.8 & 19.6 & 1.6 & 31.9 & 29.5 & 21.7 & 19.3 & 29.3 & 24.3 & 24.5 & -1.7 \\
        \midrule
        Qwen3-VL-2B & 59.4 & 61.6 & 16.3 & 16.9 & 48.7 & 21.2 & 37.4 & 45.5 & 26.1 & 35.8 & 51.2 & 16.9 \\
        Qwen3.5-2B, code scoring & 52.4 & 54.6 & 10.5 & 18.3 & 35.6 & 18.6 & 31.7 & 37.5 & 21.8 & 29.7 & 31.1 & 18.4 \\
        InternVL3.5-2B & 44.5 & 47.1 & 14.7 & 11.4 & 35.6 & 31.7 & 30.8 & 41.5 & 27.0 & 34.2 & 33.1 & 9.2 \\
        InternVL3-2B & 46.7 & 41.8 & 14.4 & 0.0 & 33.1 & 42.3 & 29.7 & 35.3 & 34.3 & 34.8 & 30.1 & -4.3 \\
        Qwen3.5-2B & 38.5 & 32.9 & 8.7 & 18.3 & 32.5 & 18.6 & 24.9 & 26.9 & 15.1 & 21.0 & 26.0 & 18.4 \\
        Qwen2.5-VL-3B & 20.4 & 20.5 & 16.3 & 7.5 & 30.5 & 38.8 & 22.3 & 15.1 & 35.5 & 25.3 & 22.0 & 7.6 \\
        SmolVLM2-2.2B & 21.9 & 3.0 & 0.0 & 4.5 & 19.9 & 11.7 & 10.2 & 12.3 & 13.6 & 12.9 & 14.0 & 4.0 \\
        \bottomrule
    \end{tabular}
    \caption{MADI results for VLX-Decide and the baselines.
Scores are chance-normalized and reported on a 100-point scale.
MADI$_6$ is the mean of the six capability scores.
In the track view, $L$ and $R$ average the unclipped scores over
localization tracks L1--L6 and reasoning tracks R1--R6, respectively,
with $\mathrm{ER}=(L+R)/2$. C-gui and C-time are reported separately.
$^{\ast}$Jev 1.14 was evaluated through its hosted API using eight
sampled frames per video as image inputs.
$^{\ddagger}$The hosted generative models received eight frames per
video and were run with low reasoning effort and a budget of 2,048
output tokens. Responses truncated by the token limit counted as
incorrect.
$^{\S}$The hosted decision APIs received the same video inputs as
Jev 1.14. Requests that failed after a retry counted as incorrect.
Provider content filters blocked 25 items for Gemini Decision~1
and five for GPT-6 Luna Decisions.}
    \label{tab:madi_all}
\end{table*}

\section{Experimental Setup}
\label{sec:experimental_setup}
The evaluation asks whether candidate-content matching improves decisions, and how performance varies across grounded capabilities. The completed experiments comprise a controlled readout study and benchmark measurements for existing models and VLX-Decide.
\providecommand{\expTBD}{\textit{TBD}}

\subsection{Benchmarks and Aggregation}
\label{sec:evaluation_benchmarks}
Decision Index reports separate text and vision tracks under its public evaluation protocol~\cite{apolinario2026decisionindex}. We report its text track, which supplies the general-decision capability, and evaluate grounded vision decisions with MADI. The baseline scores in this draft are from the public leaderboard dated November 4, 2026.

MADI reports six grounded capability scores. For source $b$ within a capability, let $a_b$ be accuracy and $c_b$ the mean of $1/K$ over its questions. The chance-normalized score is
\begin{equation}
    s_b=\min\left(1,\max\left(0,\frac{a_b-c_b}{1-c_b}\right)\right).
\end{equation}
For capability $d$ with sources $\mathcal{B}_d$, define
\begin{equation}
    S_d=\frac{1}{|\mathcal{B}_d|}\sum_{b\in\mathcal{B}_d}s_b,
    \qquad \mathrm{MADI}_6=\frac{100}{6}\sum_{d=1}^{6}S_d.
    \label{eq:madi_capability}
\end{equation}
This gives equal weight to capabilities and to sources within each capability. A source spanning capabilities contributes through the items assigned to each group. The seven-capability aggregate additionally includes the public Decision Index text score $S_{\mathrm{general}}$, rescaled to $[0,1]$,
\begin{equation}
    \mathrm{MADI}=\frac{6\,\mathrm{MADI}_6+100S_{\mathrm{general}}}{7}.
    \label{eq:madi}
\end{equation}
Models without a public text score receive MADI$_6$ only. We label these two aggregates explicitly. The track view averages unclipped chance-normalized scores over L1--L6 and R1--R6 to obtain $L$ and $R$, with $\mathrm{ER}=(L+R)/2$. C-gui and C-time are reported separately.

\subsection{Models and Training}
\label{sec:experiment_models}
VLX-Decide is trained at 2B and 27B parameters with the same decision interface. The 0.8B readout study in Section~\ref{sec:ablations} is a separate controlled experiment.

The current full-training mixture contains 3.89M questions from 2.50M text records and approximately 0.53M multimodal records. Multimodal sources include RefSpatial (200k), SAT (172k), RoboVQA (50k), Habitat person following (50k), RoboFAC (8k), MolmoAct (6k), and 48.8k records from the remaining grounding, counting, GUI, and temporal sources.

The current 2B configuration uses AdamW with learning rates $10^{-5}$ for the backbone, $10^{-6}$ for the code readout, and $10^{-3}$ for the candidate readout. The schedule uses 3\% warm-up and cosine decay to 10\% of the initial rate. Other settings are $\beta_2=0.95$, gradient clipping at 1.0, zero weight decay, a fixed vision encoder, and a zero-initialized MoR gate. Maximum sequence length is 6,144 tokens. Each device accumulates eight micro-batches, with a configured budget of 4,096 padded tokens and eight questions per micro-batch. Checkpoint selection follows the training schedule. Test items are excluded from model selection.

External comparisons include decision models from the D3, LiquidAI d1, Valen, Jev-Style, Intern-Decision, and QEV families, along with six generative vision--language models. The tables identify individual models and sizes. A 2B generative baseline is evaluated with both greedy answer generation and direct causal scoring of valid option tokens. This comparison measures the effect of the output procedure within the same model.

\begin{table}[t]
    \centering
    \small
    \setlength{\tabcolsep}{4pt}
    \begin{tabularx}{\columnwidth}{@{}Xccc@{}}
        \toprule
        \textbf{Model} & \textbf{Size} & \textbf{DI Text} & \textbf{MADI$_6$} \\
        \midrule
        Jev 1.14 & -- & 60.7 & 64.8\textsuperscript{$\ast$} \\
        KEV & 27B & 56.7 & -- \\
        LAYA & 0.4B & 6.2 & -- \\
        D3-nano & 2B & 42.2 & 50.6 \\
        LiquidAI d1-2B & 2B & 51.1 & 54.2 \\
        LiquidAI d1-Omni-2B & 2B & 49.0 & 43.0 \\
        Valen-2B & 2B & 27.0 & 44.1 \\
        Jev-Style-2B v4 & 2B & 44.4 & 43.8 \\
        Intern-Decision-2B & 2B & 19.3 & 39.9 \\
        QEV-2B & 2B & -- & 39.7 \\
        D3-mini & 4B & 54.9 & 62.1 \\
        Valen-4B & 4B & 38.7 & 50.9 \\
        Intern-Decision-4B & 4B & 38.0 & 49.7 \\
        D3-flash & 9B & 57.8 & 64.3 \\
        D3-ultra & 27B & 71.6 & 71.2 \\
        Perplexity Decider v1.3 & 27B & 69.7 & 66.1 \\
        StartLux-Decision-v1.1-\newline\hspace*{1em}27B-Instant & 27B & 72.9 & 65.0 \\
        karpo-decision-31B & 31B & 75.0 & 55.5 \\
        \midrule
        \textbf{VLX-Decide-2B} & \textbf{2B} & 64.5 & 80.4 \\
        \textbf{VLX-Decide-27B} & \textbf{27B} & \textbf{75.1} & \textbf{85.9} \\
        \bottomrule
    \end{tabularx}
    \caption{Decision Index public text-track scores (DI Text) and MADI$_6$. Baseline Decision Index scores are from the November 4, 2026 leaderboard. }
    \label{tab:main_indices}
\end{table}
\section{Results and Analysis}
\label{sec:results}
The completed readout experiment tests the effect of candidate-content matching under controlled training. The broader benchmark tables characterize existing models and compare them with VLX-Decide-2B and -27B. 

\begin{table}[t]
    \centering
    \small
    \setlength{\tabcolsep}{3pt}
    \resizebox{\columnwidth}{!}{%
    \begin{tabular}{@{}lcccccc@{}}
        \toprule
        \textbf{Readout} & \textbf{Dev} & \textbf{Seen} & \textbf{Unseen}
        & \textbf{Order} & \textbf{NLL}$\downarrow$ & \textbf{10+} \\
        \midrule
        Code readout & 69.3 & 69.8 & 64.3 & 88.7 & 0.715 & 50.9 \\
        MoR (ours) & \textbf{70.5} & \textbf{70.8} & \textbf{65.0} & \textbf{90.9} & \textbf{0.683} & \textbf{55.0} \\
        \bottomrule
    \end{tabular}}
    \caption{Readout architecture study (0.8B backbone, text decisions,
    mean of three seeds; the candidate readout pools candidates by their mean). Dev, Seen, Unseen: accuracy (\%) on the
    development split and on test splits from training and from 60
    held-out datasets. Order: percentage of in-domain test questions
    whose chosen candidate is unchanged when candidates are listed in
    reverse. NLL on in-domain test. 10+: in-domain test accuracy on
    questions with ten or more candidates.}
    \label{tab:readout_ab}
\end{table}

\subsection{Controlled Readout Study}
\label{sec:ablations}
Both readout variants start from the same 0.8B initialization and train for one epoch on 200k text-decision records, with at most 376 records per source dataset. Data order, hyperparameters, and three random seeds are matched. The zero-initialized MoR gate makes the initial predictions identical. Evaluation covers a development split, a test split from training sources, a reversed-order version of that test split, and 60 source datasets excluded from training. Paired bootstrap intervals use 2,000 question-level resamples.

Table~\ref{tab:readout_ab} shows that MoR raises mean in-domain test accuracy from 69.8\% to 70.8\%. The per-seed gains are 1.4, 0.3, and 1.4 percentage points. Development gains are 1.1, 1.1, and 1.2 points, each with a 95\% interval excluding zero. Candidate-order consistency rises from 88.7\% to 90.9\%, and NLL falls from 0.715 to 0.683. Questions with at least ten candidates gain 4.1 points, consistent with the motivation for directly comparing candidate representations.

The mean gain on held-out sources is 0.7 points. The code-only model ranges from 62.6\% to 65.8\% across seeds, so this result provides limited evidence of transfer to unseen tasks. Additional option-comparison layers, an ordinal head with type-specific temperatures, and a learned mixture of layer states did not improve on MoR in the reported study. 

\paragraph{Candidate pooling.} The three-seed study pools each candidate by the mean of its tokens. A single-seed comparison (seed 1234, same data, order, and schedule) replaces the mean with the last candidate token (Eq.~\ref{eq:pointer_pool}). Accuracy is 70.2\% vs.\ 70.4\% on development, 71.2\% vs.\ 71.1\% on the seen test split, and 64.9\% vs.\ 65.1\% on held-out sources. Order consistency is 91.8\% vs.\ 90.5\%, and in-domain NLL is 0.680 vs.\ 0.673. Every accuracy difference is within 0.2 points, with a 95\% interval that includes zero. Two further pools, the mean concatenated with the last token and a learned attention pool, were also within one point of the mean. These splits therefore do not separate the pools. VLX-Decide uses the last-token pool, which scored highest on the Decision Index text track (Table~\ref{tab:readout_di}).

\paragraph{Readouts on Decision Index (2B).}
We also compare four readouts on the Decision Index text track with a Qwen3.5-2B backbone and identical training data (Table~\ref{tab:readout_di}). The code-only readout scores each candidate's answer code from the final prompt state. The three MoR variants add the candidate score through the learned gate (Eq.~\ref{eq:score_pointer}) and differ only in the pool: the mean of the candidate's tokens, its last token, or an appended marker token (Sec.~\ref{sec:method}). The last-token pool reaches the highest text index, 60.99, which is 0.25 points above the code-only readout (60.74); the marker pool scores 60.73 and the mean pool 60.29. The last-token pool leads in Knowledge \& Reasoning and Language Understanding, by 0.9 and 0.7 points over the marker pool. The marker pool leads in Retrieval \& Classification and Arts \& Human Taste, and the code-only readout leads in Tools \& Automation. The differences between readouts are small, but the aggregate supports the last-token pool as the default for this configuration.
\begin{table}[t]
    \centering
    \small
    \setlength{\tabcolsep}{3pt}
    \resizebox{\columnwidth}{!}{%
    \begin{tabular}{@{}lcccc@{}}
        \toprule
        & \textbf{Code} & \multicolumn{3}{c}{\textbf{MoR}} \\
        \cmidrule(l){3-5}
        \textbf{Decision Index text} & \textbf{only} & \textbf{Mean} & \textbf{Last token} & \textbf{Marker} \\
        \midrule
        Text index & 60.74 & 60.29 & \textbf{60.99} & 60.73 \\
        \midrule
        Knowledge \& Reasoning & 35.1 & 36.0 & \textbf{36.7} & 35.8 \\
        Language Understanding & 61.6 & 61.0 & \textbf{61.8} & 61.1 \\
        Retrieval \& Classification & 71.7 & 72.1 & 72.1 & \textbf{72.6} \\
        Tools \& Automation & \textbf{84.2} & 81.3 & 82.7 & 82.8 \\
        Arts \& Human Taste & 60.0 & 60.0 & 59.9 & \textbf{60.2} \\
        \bottomrule
    \end{tabular}}
    \caption{Readout comparison on the Decision Index text track
    (Qwen3.5-2B backbone, same training data; higher is better).
    The mean-pool text index is recomputed from rounded task scores;
    the same procedure gives 60.69 for the code-only readout, whose
    official index is 60.74.}
    \label{tab:readout_di}
\end{table}

\subsection{Benchmark and Scaling Comparisons}
\label{sec:main_results}
Table~\ref{tab:main_indices} reports Decision Index scores and MADI$_6$. VLX-Decide-27B reaches a MADI$_6$ of 85.9 and VLX-Decide-2B 80.4. The strongest baseline is D3-ultra (27B) at 71.2, followed by Perplexity Decider v1.3 (27B) at 66.1, StartLux-Decision-v1.1-27B-Instant at 65.0, Jev 1.14 at 64.8, and D3-flash (9B) at 64.3; the best 2B baseline is LiquidAI d1-2B at 54.2. VLX-Decide-2B therefore exceeds every 27B--31B decision model on MADI$_6$, and VLX-Decide-27B exceeds the strongest baseline by 14.7 points. Decision Index text scores do not predict MADI$_6$ for these models: karpo-decision-31B has the highest baseline text score (75.0) but reaches 55.5. Gemini 3.8 Flash, which reasons before answering, scores 70.4 (Table~\ref{tab:madi_all}). On the Decision Index public text track, VLX-Decide-27B reaches 75.1, the highest score in the table, and VLX-Decide-2B reaches 64.5, above every baseline smaller than 27B.

\begin{figure}[t]
    \centering
    \includegraphics[width=8cm]{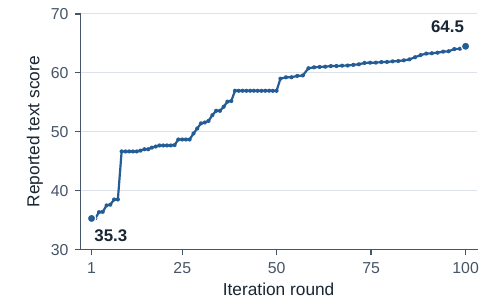}
    \caption{Recursive self-improvement of VLX-Decide-2B. The curve shows progress on the Decision Index public text track, with round-by-round reporting through round 50.}
    \label{fig:rsi}
\end{figure}

\paragraph{Progress across RSI rounds.}
Figure~\ref{fig:rsi} shows how VLX-Decide-2B improved over successive rounds of the RSI loop (Section~\ref{sec:rsi}). The public text index rose from 35.3 to approximately 47 within the first ten rounds and reached 64.5 by the end of the trajectory, a gain of 29.2 index points over the initial model. After the rapid early gains, the best recorded score plateaued near 57 for several rounds. During this period, the loop used recurring errors and the outcomes of earlier experiments to guide further changes to the training data and optimization settings. Subsequent versions broke through the plateau, first crossing 60 points and then setting a series of new best scores.

\subsection{Capability-Level Performance}
\label{sec:madi_results}
Tables~\ref{tab:madi_capabilities} and~\ref{tab:madi_all} organize results by capability and track. This view exposes differences that an aggregate can conceal. Among existing baselines, temporal understanding and motion remain substantially weaker than perception and grounding for several models. VLX-Decide-27B leads every capability and every track. Its largest gains over the strongest baseline are in temporal intelligence (75.7 vs.\ 46.2 for D3-ultra) and motion and trajectories (91.0 vs.\ 66.9 for karpo-decision-31B); the smallest are on C-gui (93.0 vs.\ 90.9 for Perplexity Decider v1.3) and in referential grounding (93.4 vs.\ 90.6 for Perplexity Decider v1.3). From 2B to 27B, MADI$_6$ rises by 5.5 points, mostly from spatial intelligence (+10.1) and action and state understanding (+7.9); temporal (75.7) and spatial intelligence (76.0) remain the weakest capabilities of VLX-Decide-27B. VLX-Decide-2B leads the baselines on perception and counting (92.9 vs.\ 90.0 for Perplexity Decider v1.3), temporal intelligence (70.6 vs.\ 46.2), and motion and trajectories (89.0 vs.\ 66.9), and trails on referential grounding (88.6 vs.\ 90.6), spatial intelligence (65.9 vs.\ 69.0 for D3-ultra), and action and state understanding (75.1 vs.\ 78.7 for Gemini 3.8 Flash). In the track view, ER is 81.1 for VLX-Decide-2B and 85.2 for VLX-Decide-27B, against 71.0 for D3-ultra and 70.4 for Gemini 3.8 Flash; VLX-Decide-2B trails a baseline only on C-gui (81.4 vs.\ 90.9). VLX-Decide is trained on the training splits of the MADI source datasets, and MADI excludes every item that shares an image or video with that training data, so MADI is separate from the training data but in-distribution for the sources.

\begin{table}[t]
    \centering
    \small
    \begin{tabularx}{\columnwidth}{@{}Xcc@{}}
        \toprule
        \textbf{Capability}
        & \textbf{2B} & \textbf{27B} \\
        \midrule
        General decisions\textsuperscript{$\dagger$}
        & 64.5 & 75.1 \\
        \quad Knowledge and reasoning
        & 41.6 & 64.2 \\
        \quad Language understanding
        & 66.6 & 76.7 \\
        \quad Retrieval and classification
        & 74.3 & 78.1 \\
        \quad Tools and automation
        & 86.1 & 88.9 \\
        \quad Arts and human taste
        & 60.0 & 68.2 \\
        Perception and counting
        & 92.9 & 96.2 \\
        Referential grounding
        & 88.6 & 93.4 \\
        Spatial intelligence
        & 65.9 & 76.0 \\
        Temporal intelligence
        & 70.6 & 75.7 \\
        Action and state understanding
        & 75.1 & 83.0 \\
        Motion and trajectories
        & 89.0 & 91.0 \\
        \midrule
        MADI, six item-based capabilities
        & 80.4 & 85.9 \\
        \textbf{MADI} (Eq.~\ref{eq:madi})
        & 78.1 & 84.3 \\
        \bottomrule
    \end{tabularx}
    \caption{Capability-level results for the VLX-Decide family
    ($S_d\times100$,
    Eq.~\ref{eq:madi_capability}). $^\dagger$General decisions have no
    MADI items: the score is the public Decision Index text-track
    score, with its category scores indented. Both models are measured on all 4,400 MADI items.
    Per-source scores and the
    track-level view are produced by the released evaluation code.}
    \label{tab:madi_capabilities}
\end{table}

\section{Conclusion}
\label{sec:conclusion}
VLX-Decide selects among supplied candidates given a natural-language instruction and multimodal context. It scores the candidates in a single forward pass, and each score maps back to the corresponding region, interface element, time interval, or trajectory. Its Mixture of Readouts combines answer-code prediction with direct matching between the instruction-conditioned representation and each candidate. In a controlled three-seed text study, this combination improved in-domain accuracy over answer-code prediction alone by 1.0 percentage point overall and by 4.1 points on questions with at least ten candidates. It also increased agreement under candidate-order reversal from 88.7 to 90.9.

We introduced MADI to evaluate grounded selection across six capabilities using 4,400 held-out image and video decisions. VLX-Decide-2B achieved a MADI$_6$  score of 80.4, exceeding the strongest evaluated baseline, D3-ultra-27B, by 9.2 points. VLX-Decide-27B scored 85.9 and ranked first on all six capabilities.

{
    \small
    \bibliographystyle{ieeenat_fullname}
    \bibliography{main}
}


\end{document}